\documentclass[10pt,twocolumn,letterpaper]{article}

\usepackage[margin=0.75in,columnsep=0.25in]{geometry}

\usepackage[T1]{fontenc}
\usepackage[utf8]{inputenc}
\usepackage{lmodern}

\usepackage{amsmath}
\usepackage{cuted} 
\usepackage{amssymb}
\usepackage{amsthm}
\usepackage{mathtools}
\usepackage{siunitx}

\usepackage{graphicx}
\usepackage{booktabs}
\usepackage{multirow}
\usepackage[font=small,labelfont=bf]{caption}
\usepackage{subcaption}
\usepackage{algorithm}
\usepackage{algpseudocode}
\usepackage{makecell}
  \newcommand{\pmc}[1]{\multicolumn{2}{c}{#1}}

\usepackage{cuted}    
\usepackage{caption}  

\usepackage{xcolor}
\usepackage{microtype}
\usepackage{fancyhdr}
\usepackage{comment}
\usepackage{lipsum}          

\usepackage[colorlinks=true,
            linkcolor=black,
            citecolor=blue!60!black,
            urlcolor=blue!60!black,
            breaklinks=true]{hyperref}
\usepackage[nameinlink]{cleveref}

\crefname{figure}{Fig.}{Figs.}
\Crefname{figure}{Figure}{Figures}
\usepackage{doi}          

\usepackage[numbers,sort&compress]{natbib}
\usepackage{natbib}

\theoremstyle{definition}

\fancypagestyle{firstpage}{%
  \fancyhf{}%
  \fancyfoot[L]{\footnotesize \textsuperscript{*}Corresponding authors: \href{mailto:eric.freiermuth@unibas.ch}{eric.freiermuth@unibas.ch}, \href{mailto:ferda.canbaz@unibas.ch}{ferda.canbaz@unibas.ch}}%
  \fancyfoot[R]{\footnotesize Preprint.}
}

\newenvironment{widabstract}
  {\begin{center}\begin{minipage}{0.88\textwidth}%
   \begin{center}\large\bfseries\abstractname\end{center}%
   \vspace{-0.4em}\small}
  {\end{minipage}\end{center}}

\usepackage{xcolor}
\algrenewcommand{\algorithmiccomment}[1]{\hfill{\color{gray}$\triangleright$ #1}}

\usepackage{tikz}
\usepackage{amsmath}
\usetikzlibrary{arrows.meta,positioning,fit,backgrounds,calc,shapes.geometric}

\definecolor{fcblue}{HTML}{2B4FD8}     
\definecolor{fcred}{HTML}{E01E2B}      
\definecolor{fcviolet}{HTML}{7B3FC4}   
\definecolor{fcorange}{HTML}{F07F12}   
\colorlet{fcpre}{fcblue}               
\colorlet{fcloop}{fcred}               
\colorlet{fcref}{fcviolet}             
\colorlet{fcerr}{fcorange}             
\colorlet{fcprebg}{fcpre!7}            
\colorlet{fcloopbg}{fcloop!7}
\colorlet{fcrefbg}{fcref!6}
\colorlet{fcpretx}{fcpre}              
\colorlet{fclooptx}{fcloop}            
\colorlet{fcreftx}{fcref}
\definecolor{fcink}{HTML}{1F2933}      
\definecolor{fcmuted}{HTML}{52606D}    
\definecolor{fcpanel}{HTML}{F5F7FA}    

\DeclareFontFamily{OT1}{fccm}{}
\DeclareFontShape{OT1}{fccm}{m}{n}{<-> cmr10}{}
\DeclareFontShape{OT1}{fccm}{m}{it}{<-> cmti10}{}
\DeclareFontShape{OT1}{fccm}{bx}{n}{<-> cmbx10}{}
\DeclareFontShape{OT1}{fccm}{bx}{it}{<-> cmbxti10}{}
\DeclareFontShape{OT1}{fccm}{b}{n}{<-> ssub * fccm/bx/n}{}
\DeclareFontFamily{OT1}{fccmtt}{\hyphenchar\font=-1}
\DeclareFontShape{OT1}{fccmtt}{m}{n}{<-> cmtt10}{}
\DeclareFontFamily{T1}{fccm}{}
\DeclareFontShape{T1}{fccm}{m}{n}{<-> ec-lmr10}{}
\DeclareFontShape{T1}{fccm}{m}{it}{<-> ec-lmri10}{}
\DeclareFontShape{T1}{fccm}{bx}{n}{<-> ec-lmbx10}{}
\DeclareFontShape{T1}{fccm}{bx}{it}{<-> ec-lmbxi10}{}
\DeclareFontShape{T1}{fccm}{b}{n}{<-> ssub * fccm/bx/n}{}
\DeclareFontFamily{T1}{fccmtt}{\hyphenchar\font=-1}
\DeclareFontShape{T1}{fccmtt}{m}{n}{<-> ec-lmtt10}{}
\newcommand{\fcfont}{\renewcommand*{\rmdefault}{fccm}\renewcommand*{\ttdefault}{fccmtt}\rmfamily}

\newlength{\fcboxw}                    
\newlength{\fcnarroww}                 
\newcommand{\fclane}{4mm}              
\newcommand{\fcgap}{3.5mm}             
\newcommand{\fctitle}{4.5mm}           

\newcommand{\fcstep}[3][fcink]{\textcolor{#1}{\textbf{#2}}\\[1pt]{\scriptsize\color{fcmuted}#3}}

\tikzset{
  fc picture/.style={node distance=\fcgap, every node/.style={font=\footnotesize, text=fcink}},
  fc box/.style={draw=#1, rectangle, rounded corners=2pt, line width=0.6pt, fill=white,
                 text width=\fcboxw, align=flush center, inner sep=3pt},  
  fc box/.default=fcink,
  fc narrow/.style={text width=\fcnarroww},  
  fc io/.style={fc box=fcmuted, fill=fcpanel},
  fc arrow/.style={draw=#1, line width=0.6pt, -{Stealth[length=4pt,width=3.2pt]}},
  fc arrow/.default=fcink,
  fc decision/.style={draw=fcloop, diamond, aspect=2.6, line width=0.6pt, fill=white,
                      inner sep=1pt, font=\scriptsize\bfseries},
  fc frame/.style={draw=#1, rounded corners=4pt, line width=0.6pt, inner sep=2.5mm},
  fc title/.style={font=\footnotesize\bfseries, text=#1},
  fc note/.style={font=\scriptsize, text=#1},
  fc note/.default=fcmuted,
}

\newcommand{\fcoverhead}{1.2cm}        
\newcommand{\jaxpeakfitflowchart}[1][]{%
\begingroup
\if\relax\detokenize{#1}\relax          
  \setlength{\fcboxw}{\dimexpr\linewidth-\fcoverhead\relax}%
  \ifdim\fcboxw>6.4cm \setlength{\fcboxw}{6.4cm}\fi
\else
  \setlength{\fcboxw}{#1}%
\fi
\setlength{\fcnarroww}{\dimexpr\fcboxw-2\dimexpr\fclane\relax\relax}%
\fcfont                                 
\begin{tikzpicture}[fc picture]

\node[fc io] (input)
  {\fcstep{Spectrum $(\mathbf{X}, \mathbf{Y})$}{Baseline, min-max normalization}};

\node[fc box=fcpre, below=10mm of input] (seed)
  {\fcstep{Peak seeding}{\texttt{quick\_seed}, or user-given centers}};

\node[fc box=fcpre, below=of seed] (model)
  {\fcstep{Differentiable peak model}{%
   Matrix representation of optimization problem,
   bounds via smooth maps of $c_i$, $w_i$, $h_i$, $\eta_i$, $a_i$}};

\coordinate (laneX) at ($(model.east)+(-0.3pt,0)$);

\node[fc box=fcloop, fc narrow, below=13.5mm of model] (loss)
  {\fcstep{Loss}{$\mathcal{L}(\theta) = \left|\left| \hat{\textbf{Y$_\theta$}} - \textbf{Y}_{\text{spectra}} \right|\right|^2_2 + \lambda \sum_{i=1}^N |h_i|$}};

\node[fc box=fcloop, fc narrow, below=of loss] (adam)
  {\fcstep{Adam update}{Gradient $\nabla_\theta\mathcal{L}$ by automatic differentiation}};

\node[fc decision, below=of adam] (conv) {converged?};
\path let \p1=(model.west), \p2=(conv.west) in
  node[fc note, align=flush right, inner sep=0.5mm, text width=\x2-\x1-2.5mm, anchor=east]
  (crit) at ($(conv.west)+(-1.5mm,0)$) {rel.\ $\Delta\mathcal{L}<{}$tol,\\ or step\,/\\ time limit};

\coordinate (laneA) at (loss.east -| laneX);                   
\draw[fc arrow=fcloop] (conv.east) -- node[fc title=fclooptx, above, pos=0.35] {no}
  (conv.east -| laneA) -- (laneA) -- (loss.east);
\node[fc note=fclooptx, rotate=90, anchor=north, xshift=0.8mm] (laneAlabel)
  at ($(laneA)!0.5!(conv.east -| laneA)$) {next steps};

\node[fc box=fcref, fc narrow, below=15.5mm of conv] (prune)
  {\fcstep{Pruning}{Drop $h_k<\tau\,h_{\max}$}};

\node[fc box=fcref, fc narrow, below=of prune] (reopt)
  {\fcstep{Re-optimize}{Adam on the reduced model, no $\ell^1$}};

\coordinate (laneB) at (prune.east -| laneX);
\draw[fc arrow=fcref] (reopt.east) -- (reopt.east -| laneB) -- (laneB) -- (prune.east);
\node[fc note=fcreftx, rotate=90, anchor=north, xshift=0.8mm] (laneBlabel)
  at ($(laneB)!0.5!(reopt.east -| laneB)$) {$\times$ rounds};

\node[fc box=fcerr, below=7.5mm of reopt] (unc)
  {\fcstep{Uncertainties}{Jacobian $J$ computed +
   Gauss--Newton $s^2\,(J^{\top}J)^{-1}$}};

\node[fc io, below=of unc] (result)
  {\fcstep{Result}{Per peak: $c_i$, $h_i$, $w_i$, $\eta_i$, $a_i$, area, fit, residual, $R^2$, covariance, in the data's units}};

\draw[fc arrow] (input) -- (seed);
\draw[fc arrow=fcpre] (seed) -- (model);
\draw[fc arrow] (model) -- (loss);
\draw[fc arrow=fcloop] (loss) -- (adam);
\draw[fc arrow=fcloop] (adam) -- (conv);
\draw[fc arrow] (conv) -- node[fc title=fclooptx, right, pos=0.12] {yes} (prune);
\draw[fc arrow=fcref] (prune) -- (reopt);
\draw[fc arrow] (reopt) -- (unc);
\draw[fc arrow] (unc) -- (result);

\coordinate (preTop)  at ($(seed.north)+(0,\fctitle)$);         
\coordinate (preBot)  at ($(model.south)+(0,-1mm)$);
\coordinate (loopTop) at ($(loss.north)+(0,\fctitle)$);
\coordinate (loopBot) at ($(conv.south)+(0,-3mm)$);
\coordinate (refTop)  at ($(prune.north)+(0,\fctitle)$);
\coordinate (refBot)  at ($(reopt.south)+(0,-1mm)$);
\begin{scope}[on background layer]
  \node[fc frame=fcpre, fill=fcprebg, fit=(preTop)(preBot)(seed)(model)
    (crit.west |- preTop)(laneAlabel.south |- preTop)] (preframe) {};  
  \node[fc frame=fcloop, fill=fcloopbg, fit=(loopTop)(loopBot)(loss)(adam)(crit)(laneAlabel)]
    (loopframe) {};
  \node[fc frame=fcref, fill=fcrefbg, dashed, fit=(refTop)(refBot)(prune)(reopt)(laneBlabel)
    (crit.west |- refTop)] (refframe) {};                       
\end{scope}
\node[fc title=fcpretx, anchor=north west] at ($(preframe.north west)+(1.2mm,-0.8mm)$)
  {Model set-up};
\node[fc title=fclooptx, anchor=north west] at ($(loopframe.north west)+(1.2mm,-0.8mm)$)
  {Optimization loop};
\node[fc note=fclooptx, anchor=north east] at ($(loopframe.north east)+(-1.2mm,-0.9mm)$)
  {JIT-compiled (XLA)};
\node[fc title=fcreftx, anchor=north west] at ($(refframe.north west)+(1.2mm,-0.8mm)$)
  {Refinement};
\node[fc note=fcreftx, anchor=north east] at ($(refframe.north east)+(-1.2mm,-0.9mm)$)
  {optional};

\end{tikzpicture}%
\endgroup
}

\title{\bfseries\LARGE JaxPeakFit : Accelerated Multi-Peak Fitting with JAX \\[0.2em]
       \large\mdseries Fast Multi-Peak fitting using Gaussian, Lorentzian, and (split) pseudo-Voigt profiles.}

\author{%
  \large Eric Freiermuth$^{1,*}$, \quad Carlo Seppi$^{1}$, \quad Francesco Boschetto$^1$, \\ 
  \quad Peter Wahl$^{2,3,4}$,  \quad Philippe C. Cattin$^{5}$, \quad and Ferda Canbaz$^{1,*}$\\[0.5em]
\parbox{\linewidth}{\centering\footnotesize
  $^{1}$Center for Intelligent Optics, Department of Biomedical Engineering, University of Basel, Allschwil, Switzerland\\
  $^{2}$Department of Biomedical Engineering, University of Basel, Allschwil, Switzerland\\
  $^{3}$Endo-Team, Birshof Hospital, Muenchenstein, Switzerland\\
  $^{4}$ARTORG Center for Biomedical Engineering Research, Faculty of Medicine, University of Bern, Bern, Switzerland\\
  $^{5}$Center for medical Image Analysis and Navigation, Department of Biomedical Engineering, University of Basel, Allschwil, Switzerland
}\\[0.3em]
}

\date{\today}

\begin{document}

\makeatletter
\twocolumn[{%
  \begin{@twocolumnfalse}
    \maketitle
    \begin{widabstract}
      Spectroscopic analysis often relies on fitting peaks to a given spectrum or signal. The number of peaks as well as their overlap can be computationally challenging for regular solvers as the number of degrees of freedom is increasing. This manuscript introduces JaxPeakFit, a Multi-Peak fitting solution, on one-dimensional data, using automatic differentiation and Adam optimizer. The algorithm is built on JAX, a high-performance array computing library for Python, and fits Gaussian, Lorentzian, pseudo-Voigt and split pseudo-Voigt profiles using exact gradients, computed via automatic differentiation. The package further provides features tailored to vibrational spectroscopy, such as peak and shoulder seeding, peak pruning and per-peak parameter bounding. In benchmarks against lmfit, pyMultiFit, and NLSQ, it achieves comparable accuracy and enhanced stability in a fraction of their runtime, on both CPU and GPU. On suitable hardware, a spectrum with 100 peaks is fitted in well under one second, which makes a real-time fitting during acquisition feasible. Moreover, compatibility with float32 ensures hardware acceleration without precision loss even on consumer-grade NVIDIA GPUs. 
      \\[0.6em]
    \end{widabstract}
    \vspace{1.5em}
  \end{@twocolumnfalse}
}]
\makeatother
\thispagestyle{firstpage}


\section{Introduction}
\label{sec:intro}

Raman spectroscopy is a non-destructive  characterization technique, which enables collecting significant biochemical information without compromising the structural integrity of samples. Raman spectroscopy measures the number of inelastically scattered photons from a sample, leading to a specific count number within a certain bandwidth associated with the wavenumbers\,\cite{Jones2019Raman}. Depending on the content and molecular structure, Raman spectra may involve well-defined and distinct peaks or multiple overlapping peaks within the measurement range. 
 
\noindent For biological tissue analysis, peak intensity ratios are attractive because they cancel out focusing and laser-intensity effects that plague absolute intensities. Intensity ratios serve three main purposes: classifying tissue pathologies (cancer vs. normal)\,\cite{Huang2003}, quantifying biochemical composition (protein/lipid/nucleic acid balance)\,\cite{Abramczyk2018, ijms20143398,mourant2006comparison}, and building multivariate diagnostic models\,\cite{Rimskaya2024MultiWavelength}.
However, reliable intensity ratios require the contribution of each individual band. When bands overlap, the measured count at a given wavenumber is the sum of several contributions, so peak heights cannot simply be read off the spectrum. Instead, the spectrum must be decomposed into its constituent bands by fitting a model of overlapping peak profiles\,\cite{Meier2005}.


\noindent These peaks can be modeled by so-called pseudo-Voigt functions (or Gaussian-Lorentzian), which are a linear mix between Gaussian and Lorentzian profiles \cite{Yuan2017An}. Fitting one single peak is computationally trivial, but as the number of peaks is increasing, the number of degrees of freedom generally scales proportionally. Defining the intensities corresponding to distinct peaks in the case of overlapping peaks becomes challenging since the numerical solution to this problem is non-unique \cite{DeWeijer1994CURVE-FITTING}. Moreover, the optimization problem is non-convex, so local optimizers converge to the minimum nearest to their starting point, and the result depends strongly on the initial parameter estimates (seeds). Classical seeding procedures, based on local maxima or derivatives tend to miss weak shoulders on larger bands. 

\noindent In tissue studies, this decomposition must be repeated for every spectrum of a Raman map or clinical dataset, often amounting to $10^4$–$10^6$ spectra with tens of peaks each. At this scale, regular solvers like \verb|scipy.curve_fit| using non-linear least squares optimization\,\cite{virtanen2020scipy} fail to solve the problem in a reasonable amount of time. However, modern frameworks such as JAX, a high-performance array computing library for Python, combines just-in-time compilation with automatic differentiation (AD), which removes Python overhead while giving access to optimizers developed in the machine-learning field \cite{jax2018github}.

\noindent In this work, we present JaxPeakFit \cite{freiermuth2026jaxpeakfit}, a high-performance algorithm that utilizes AD and the Adam optimizer\,\cite{kingma2014adam} over a custom loss function to significantly accelerate the fitting of Gaussian, Lorentzian, and (split) pseudo-Voigt peaks in one-dimensional data. Additionally, a custom seeding algorithm with increased sensitivity to peak shoulders is introduced  to correct the limitations of classical seeding procedures. The proposed algorithm is then benchmarked, in terms of speed and robustness, against popular fitting frameworks. Both single (float32) and double (float64) precision are evaluated for the proposed method.


\section{Related Work}
\label{sec:related}

Multi-peak fitting is not a new problem as it has been addressed by numerous software with similar motivations. The next paragraphs introduce some related Python packages to provide a solid background. 

\paragraph{lmfit\,\cite{newville_2014_11813}} A specialized library for non-linear least squares optimization and curve fitting, \texttt{lmfit} acts as a high-level wrapper for \texttt{scipy.optimize}. It provides an extensive collection of pre-defined models and optimizers including the Levenberg-Marquardt method, making it a preferred tool for complex peak-fitting tasks \cite{Levenberg1944A, Marquardt1963An}.

\paragraph{pyMultiFit\,\cite{Bukhari2025}} A Python package for fitting multiple models, or mixtures of models, to data. It also acts as a high-level wrapper for \texttt{scipy.optimize}, but exposes the composite model as a single flat parameter vector rather than a tree of named-parameter objects, giving lower per-evaluation overhead when many components are fitted simultaneously. Its built-in library covers statistical distributions rather than spectroscopic line-shapes. Lorentzian and pseudo-Voigt profiles must be supplied by a custom function.

\paragraph{NLSQ\,\cite{hofer2022jaxfit}}  Originally called JAXFit, it's an optimized library using JAX to accelerate non-linear least squares curve fitting. It can run the Jacobian and linear-algebra operations on the GPU through JAX. It can be used as a drop-in replacement to \verb|scipy.optimize|.


\paragraph{MapsTorch\,\cite{Yin2026}} An open-source package for X-ray fluorescence (XRF) analysis that recasts the classic MAPS spectrum model as a fully differentiable computation graph in PyTorch. Rather than wrapping a classical least squares solver, it uses AD to obtain exact gradients and fits the model with first-order optimizers such as Adam. \\

\noindent Python packages that wrap \verb|scipy.optimize|, such as lmfit or pyMultiFit, are well suited to fitting a small number of peaks, but rely on classical CPU-bound algorithms that do not exploit modern hardware acceleration. NLSQ addresses this limitation by running the least squares solver on the GPU. MapsTorch is the closest existing work to ours in its use of AD-based optimization for spectral fitting, but it could not be included in our benchmark because its forward model is specific to XRF. 
It cannot fit independent peaks with free centers, widths and line-shapes, such as the Lorentzian or (split) pseudo-Voigt profiles found in vibrational spectra. Adapting it to this setting would mean replacing its forward model, so the comparison would no longer evaluate MapsTorch itself. 


\section{Methods}
\label{sec:methods}

\subsection{Optimization Problem}

Let us define the one-dimensional vectors $\mathbf{X}$ and $\mathbf{Y}$:
\begin{equation}
    \mathbf{X} = (x_1, \ldots,x_k,\ldots,x_M) , \quad \mathbf{Y} = (y_1,\ldots,y_k,\ldots,y_M) \ ,
\end{equation}
where $x_k$ and $y_k$ denote the discretized values along the two axes of the spectrum, and $M$ is the number of data points.

\noindent $N_0$ initial peaks are defined and the parameters depend on the type of function decided by the user. The Gaussian and Lorentzian functions are defined as
\begin{align}
    G(x_k; c_i, w_i, h_i) &= h_i\exp\left({\dfrac{-(x_k-c_i)^2}{w_i^2/(4\ln2)}}\right) \quad \text{ ,} \label{eq:gaussian}\\
    L(x_k; c_i, w_i, h_i) &= h_i\dfrac{(w_i/2)^2}{(x_k-c_i)^2 + (w_i/2)^2} \quad \text{ .} \label{eq:lorentzian}
\end{align}
where, $c_i$ is the center, $w_i > 0 $ the full-width at half maximum (FWHM), and $h_i>0$ the height of the peak $i\in \mathbb{N}$ with \mbox{$1\leq i\leq{N_0}$}. The most general function that can be represented in this model is the split pseudo-Voigt profile given by Eq.\,(\ref{eq:split_pseudo_voigt}). This is a weighted mix between Gaussian and Lorentzian with a split term to account for asymmetries. Split functions can be seen as two peaks with different FWHM ($w^L_i$ left wing; $w^R_i$ right wing) fused together at the center. The resulting split pseudo-Voigt functions are characterized by the mixing coefficient $0\leq\eta_i\leq1$, and the split term $a_i$ given by  
\stepcounter{equation}   
\begin{equation}\label{eq:a_and_w}
    a_i  = \dfrac{w_i^R - w_i^L}{w_i^R + w_i^L}, \ \text{and then}\ w_i=\dfrac{w^R_i+w^L_i}{2} \ .
\end{equation}

\begin{figure*}
\addtocounter{equation}{-2} 
\begin{equation}\label{eq:split_pseudo_voigt}
SpV(x_k; c_i, w_i, h_i, \eta_i, a_i) = \begin{cases}
\eta_i\, G(x_k; c_i, \underbrace{w_i(1-a_i)}_{w_i^L}, h_i) + (1-\eta_i)\, L(x_k; c_i, \underbrace{w_i(1-a_i)}_{w_i^L}, h_i) & x_k < c_i \\
\eta_i\, G(x_k; c_i, \underbrace{w_i(1+a_i)}_{w_i^R}, h_i) + (1-\eta_i)\, L(x_k; c_i, \underbrace{w_i(1+a_i)}_{w_i^R}, h_i) & x_k \ge c_i
\end{cases}
\end{equation}
\stepcounter{equation}   
\begin{equation}\label{eq:loss_function}
    \mathcal{L}(\mathbf{X}; \theta) =
    \left\lVert \sum^N_{i=1} \underbrace{f(\mathbf{X}; c_i, w_i, h_i, \eta_i, a_i)}_{f_i} - \mathbf{Y}_{\text{spectra}} \right\rVert^2_2 + \lambda \sum_{i=1}^N |h_i| \ .
\end{equation}
\hrulefill
\end{figure*}

\noindent See the \autoref{app:B_split_pseudo_voigt} for additional information. Retrieving the Gaussian or Lorentzian functions reduces to setting either $\eta_i$ to $\{0,1\}$ and $a_i$ to 0.  \\

\paragraph{Loss function:} The loss is given by Eq.\,(\ref{eq:loss_function}). It combines an $\ell^2$ data-fidelity term, which measures the misfit between the model and the target spectrum $\mathbf{Y}_{\text{spectra}}$, with an $\ell^1$ penalty on the peak heights that promotes sparsity. This penalty drives the heights of redundant peaks towards zero during the optimization, so that only the necessary components remain active. This enables to set a generous $N\leq N_0$ and let the algorithm reduce to the essential peaks, with the sparsity parameter $\lambda>0$. To optimize this with AD, i.e. JAX, it is essential to obtain a matrix representation of the problem. Let us define the matrix $\Delta\mathbf{X}$ as follows
\begin{equation}
\Delta\textbf{X} = 
\begin{pmatrix}
  x_1 - c_1 & x_1 - c_2 & \cdots & x_1 - c_N \\
  x_2 - c_1 & x_2 - c_2 & \cdots & x_2 - c_N \\
  \vdots     & \vdots     & \ddots & \vdots     \\
  x_M - c_1 & x_M - c_2 & \cdots & x_M - c_N
\end{pmatrix}
\in \mathbb{R}^{M \times N} \ .
\end{equation}

\noindent  From this form it is trivial to go to the matrix representation of $\mathbf{F}=(f_1,\ldots,f_N)$, which computes the split pseudo-Voigt functions at each $x_k - c_i$ point. Every $f_i$ is a vector containing the selected unique peak function, which can be a Gaussian, Lorentzian or (split) pseudo-Voigt, e.g. $SpV$, evaluated at all the data points. The estimator $\hat{\textbf{Y}_\theta}$ is now given by
\begin{equation}
    \hat{\textbf{Y}_\theta} = \sum_i {f}_i \ , \text{with} \ f_i = 
    \begin{pmatrix}
  f(x_1 - c_i\,;\, w_i, h_i, \eta_i, a_i)  \\
  f(x_2 - c_i\,;\,w_i, h_i, \eta_i, a_i)  \\
  \vdots     \\
  f(x_M - c_i\,;\,w_i, h_i, \eta_i, a_i) 
\end{pmatrix}
\end{equation}
\noindent which is a summation of all matrix columns. This gives the following combined loss
\begin{equation}
    \mathcal{L}(\mathbf{X};\theta) = \left|\left| \hat{\textbf{Y}_\theta} - \textbf{Y}_{\text{spectra}} \right|\right|^2_2 + \lambda \sum_{i=1}^N |h_i| \ ,
\end{equation}
where $\theta$ is the parameter collection. The loss gradient, $\partial\mathcal{L}/\partial\theta$, can then be computed efficiently by AD. This gradient is passed to the Adam optimizer, which performs the parameter updates with a fixed base learning rate (default 0.05) and an adaptive step size for each parameter. Notably, all spectra are normalized prior to the AD process; this ensures that the effective magnitude of the learning rate remains consistent across varying signal scales. The optimization runs for at most \verb|n_iter| iterations (default 5000), or stops earlier when the early-stopping criterion is met ($\Delta\mathcal{L}/\mathcal{L}<10^{-3}$). To avoid physically meaningless values, each parameter is bounded through a differentiable transformation, and \autoref{tab:parameters} lists the functions used.

\begin{table}[H]
  \centering
  \caption{Optimization parameters and their corresponding bounding function.}
  \label{tab:parameters}
  \small
  \begin{tabular}{lcc}
    \toprule
    Parameter & Bound & Function \\
    \midrule
    Center, $c_i$  & unbound &  raw\\
    FWHM, $w_i$   & >0 & softplus \\
    Height, $h_i$  & >0 & softplus \\
    Mixing, $\eta_i$  & [0, 1] & sigmoid \\
    Split, $a_i$  & (-1, 1) & $\tanh$ \\
    \bottomrule
  \end{tabular}
\end{table}

\subsection{Peak Seeding}

One important aspect of multi-peak fitting is the initial guess, also called peak seeding. In vibrational spectra, the measured profile alone rarely shows how many components it contains or where they lie. A good initial guess should therefore place a peak at each band position, such that the fit starts close to a physically meaningful solution. The most common way to address this problem in Python is via \verb|scipy.signal.find_peaks| on a smoothed spectrum obtained via a \verb|scipy.ndimage.gaussian_filter1d| for example. However, this function alone is not enough for detecting peak shoulders. To correct for this defect a second curvature pass, i.e. second derivative peak finding is used. A custom seeding function called \verb|quick_seed| is provided in the repository to perform this task. The latter takes as parameters the maximum number of initial peaks, the smoothing $\sigma$ and the minimum separation between two consecutive peaks. 

\noindent This initial guess may contain more peaks than are actually present in the spectrum. 
During the optimization, the $\ell^1$ penalty drives the amplitudes of superfluous peaks toward zero. Peaks whose amplitude falls below a threshold are then pruned, i.e., removed from the refinement loop.
Alternatively, the user can decide to manually provide their own seeding, giving estimated center, FWHM and/or height to the solver.

\subsection{Baseline}

Baseline correction prior to peak fitting is often necessary. Removing a slowly varying background, such as a first- or second-order polynomial, prevents the fitted peaks from drifting to compensate for the baseline. The proposed tool therefore includes an optional polynomial baseline correction to account for such contributions. Spectra with more complex backgrounds, e.g. Raman spectroscopy for biological samples, require more advanced methods such as 4S Peak Filling, which estimates the baseline through iterative mean suppression \cite{4speak}.

\subsection{Uncertainties}\label{sec:error_method}

Linearized covariance $C = s^2 (J^TJ)^{-1}$ is used to estimate parameter uncertainties. This equation is obtained via the Gauss-Newton approximation of the Hessian. $J$ stands for the Jacobian of the model with respect to the physical peak parameters at the optimum, and $s^2 = \lVert \hat{\mathbf{Y}_\theta} - \mathbf{Y}_{\text{spectra}} \rVert_2^2  /(M-p)$ is the residual variance, $p$ being the number of fitted parameters. This operation needs to be performed only once at the end of the iterations, meaning that it adds only a small amount of computation time to the full process. Furthermore, the user is able to deactivate this computation to speed up the process when uncertainties are less meaningful. For a high number of overlapping peaks, the uncertainty is expected to be very large since multiple configurations of peaks can lead to a very similar fit. This correctly indicates that single-peak parameters are not uniquely determined, whereas sums over neighboring peaks (e.g. band areas) should remain better constrained. Moreover, the Jacobian is computed on bounded parameters, meaning that once the parameter nears the bounding condition, the linear approximation becomes unreliable.

\subsection{Pruning}

\begin{figure}[H]
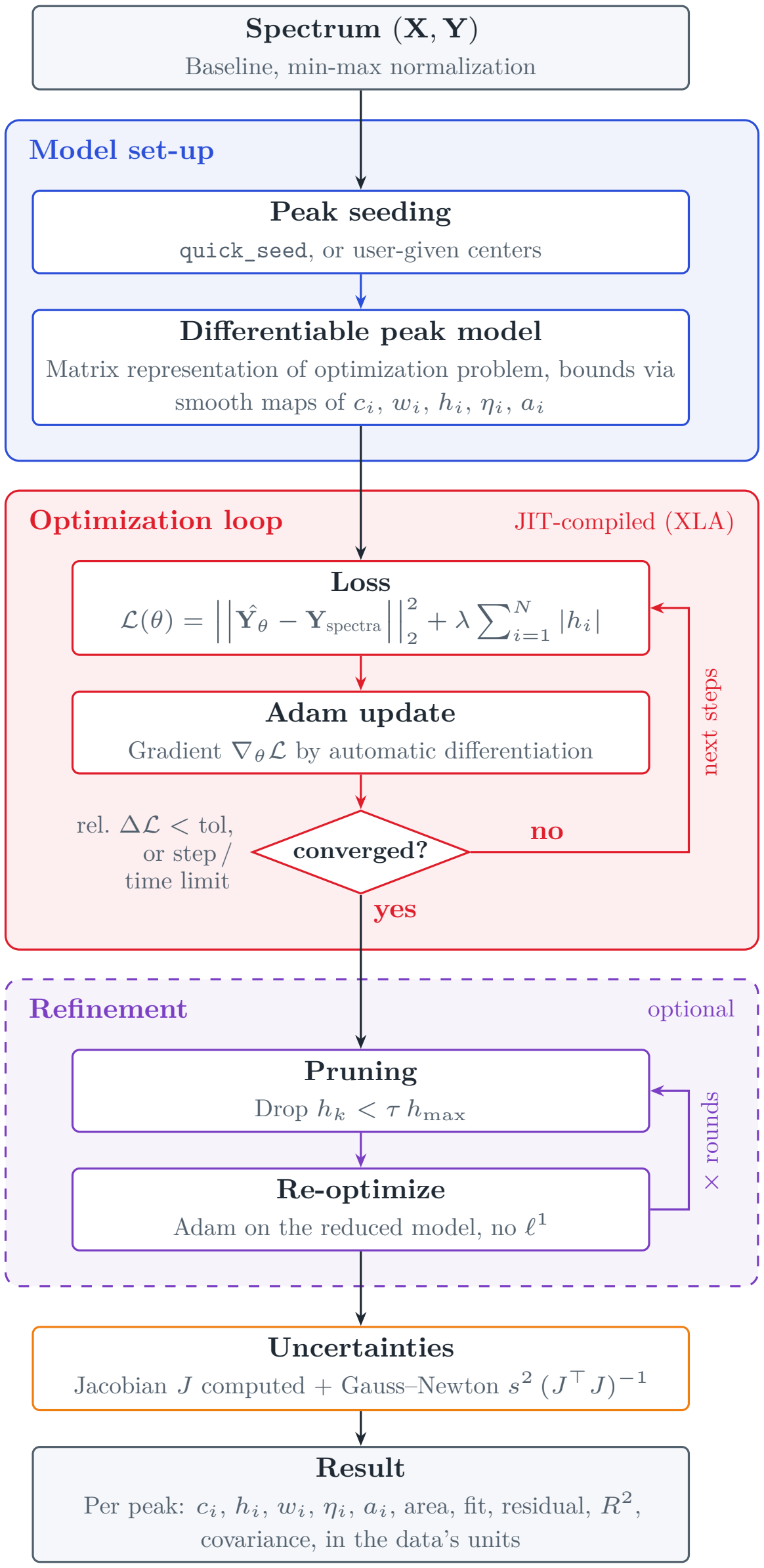

  \centering
  \jaxpeakfitflowchart          
  \caption{Algorithmic structure of JaxPeakFit, showing the sequence of steps performed during a fit.}\label{fig:flowchart}
\end{figure}

The user can choose to activate pruning which will proceed to small peak suppression after a certain number of iterations, in order to reduce the overall peak population. The solver will then recalculate an optimized solution given the missing peaks. The number of pruning cycles and the number of iterations per cycle are also defined by the user. The flowchart in \cref{fig:flowchart} illustrates the full fitting workflow, including this additional step.

\subsection{Additional Bounds}

To maintain physical relevance over mathematical convenience, it is important to introduce additional bounds for the peak parameters. These bounds are enforced by classical clamping instead of bounding functions. For example, the center should be bounded inside the signal range, otherwise, the tail of a very large peak outside of the signal range could act as an artificial baseline. Depending on the analyzed sample, Raman bandwidths vary considerably, from a few \unit{\per\centi\metre} in crystalline solids to several tens or even hundreds of \unit{\per\centi\metre} in amorphous or hydrated materials, fixing then to a certain range can be beneficial to the processing. 


\subsection{Flowchart}\label{sec:flowchart}

\subsection{Floating point precision}

Adam requires a high number of iterations to optimize the solution, which can appear as a drawback compared to non-linear least squares. However, each iteration has a low computational cost compared to a single Levenberg–Marquardt step as computed by NLSQ or lmfit. The real advantage is that Adam relies on first-order updates, which are tolerant to numerical noise and therefore make float32 computation viable. NLSQ, in contrast, uses float64 by default to ensure the numerical stability of the second-order updates. However, consumer-grade NVIDIA GPUs contain very few float64 units, which are present mainly for compatibility purposes, resulting in a float64 throughput of only 1/64 of the float32 throughput \cite{nvidia2025blackwell}. High float64 throughput is reserved for data-center GPUs (e.g. NVIDIA V100, A100, H100). JaxPeakFit is implemented both with float32 and float64 computation, allowing the local hardware to be used at its full potential. 
Note that on CPUs, precision is less critical as float64 throughput is typically half that of float32.



\section{Examples}
\label{sec:examples}

\begin{figure}[H]
    \centering
    \includegraphics[width=1\linewidth]{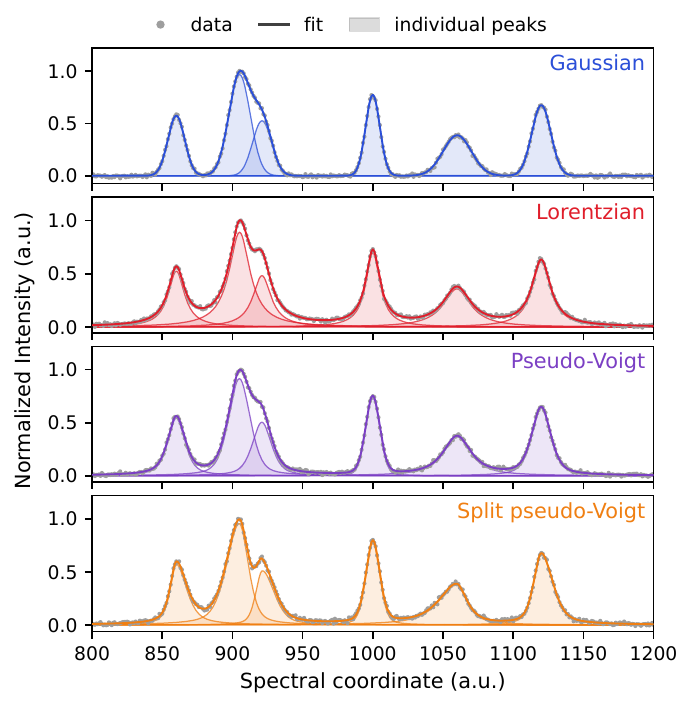}
    \caption{Fitting example, on synthetic data, using JaxPeakFit for different profile types.}
    \label{fig:ex1_synth}
\end{figure}

To demonstrate the proposed framework and provide a better understanding of the problem statement, this section presents some examples for the different function profiles. As a first example, we generated a small synthetic spectrum, the center, median FWHM and height are held constant across all profiles; diversity is introduced by adding and varying the parameters $\eta$ and $a$. This example is shown in \cref{fig:ex1_synth}. We can clearly distinguish the specificity of the different functions. A Lorentzian peak has a sharper center and heavier, slower-decaying tails than a Gaussian peak of the same width. The split pseudo-Voigt extends the classic pseudo-Voigt with a split term $a$, which allows it to model asymmetric peaks.

\begin{figure}[H]
    \includegraphics[width=0.99\linewidth]{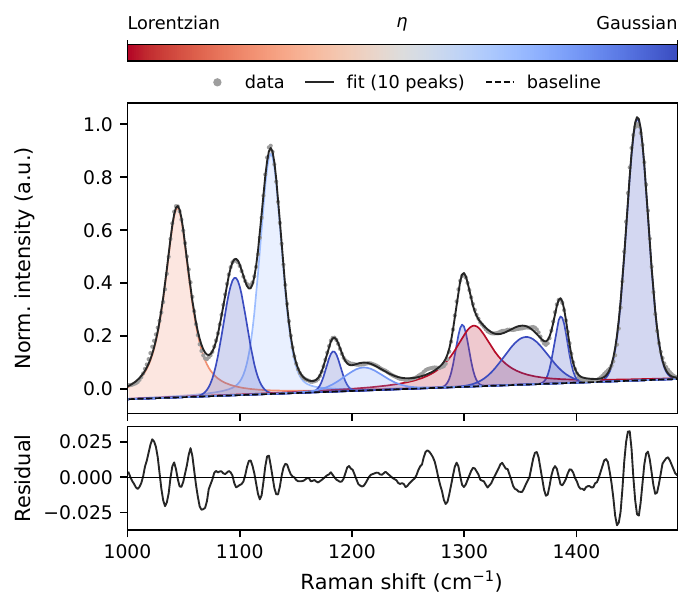}
    \caption{Fitting example on a measured Raman spectrum (on a Shimadzu AIMsight Raman/FTIR microscope) of polylactic acid, using JaxPeakFit with 10 pseudo-Voigt peaks and a simple baseline correction (1000–1490 \unit{\per\centi\metre}, $R^2= 0.998$).}
    \label{fig:ex2_raman}
\end{figure}

\begin{figure}[H]
    \centering
    \includegraphics[width=1\linewidth]{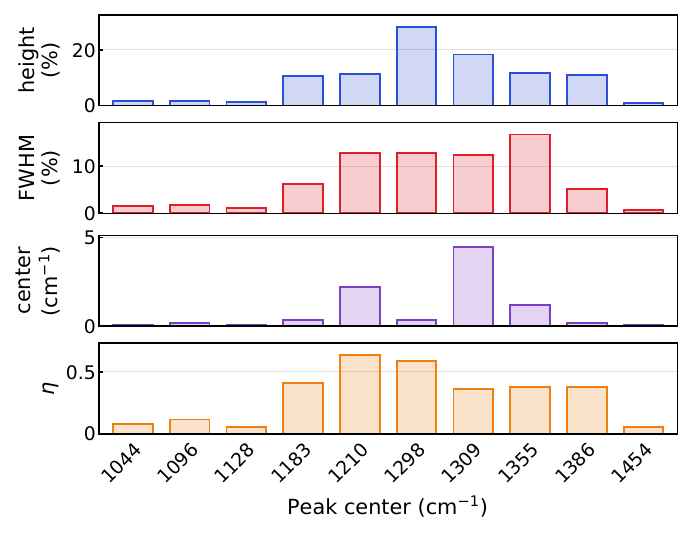}
    \caption{Standard uncertainties ($1\sigma$) of the 10 pseudo-Voigt peaks fitted to a measured Raman spectrum of polylactic acid (1000–1490 \unit{\per\centi\metre}, $R^2$ = 0.998). From top to bottom: height and FWHM, relative to their fitted values; center, in \unit{\per\centi\metre}; and the mixing parameter $\eta$ in absolute value.}
    \label{fig:ex2_uncertanties}
\end{figure}

\noindent  A second example shows a pseudo-Voigt fitting on a measured Raman spectrum of polylactic acid, featuring a soft degree 2 polynomial baseline correction, see \cref{fig:ex2_raman}. Parameter uncertainties are estimated using the Gauss-Newton approximation, as detailed in \autoref{sec:error_method}. \Cref{fig:ex2_uncertanties} shows the standard uncertainties ($1\sigma$) of these parameters for the 10 fitted peaks, which fall into two distinct regimes. The four peaks between 1290 and 1400 \unit{\per\centi\metre} overlap strongly, so their parameters partially compensate for one another, giving uncertainties of \qtyrange{11}{28}{\percent} on their heights. For well-separated peaks, such as those at 1044, 1096, 1128 and 1454 \unit{\per\centi\metre}, the uncertainties become negligible, below \qty{2}{\percent} on height and FWHM. In both regimes $\eta$ is the least constrained parameter, since varying it mainly alters the wings of a peak and changes the residual only marginally. Despite these localized uncertainties, the model closely fits the experimental data, with a coefficient of determination $R^2 = 0.998$.


\begin{figure*}[t]
    \centering
    \includegraphics[width=1\textwidth]{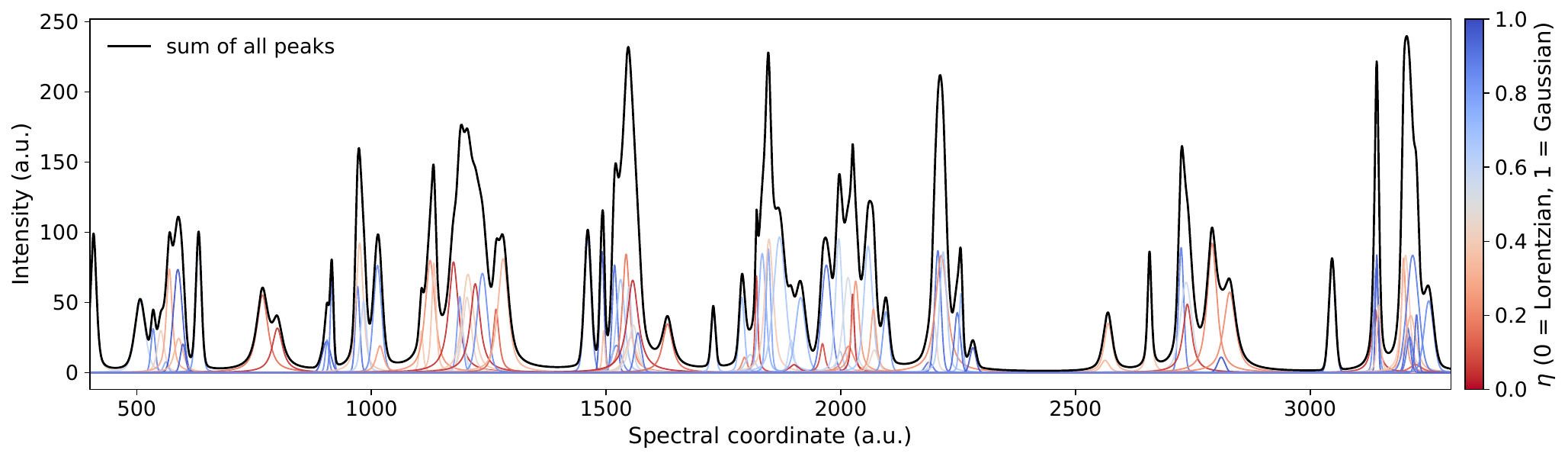}
    \captionof{figure}{Synthetic pseudo-Voigt spectrum used for benchmarking for different number of data points : 100 peaks, 40 placed overlapping, gaussian white noise with a standard deviation of 0.4. This represents the ground-truth of the first benchmark. }
    \label{fig:synth_spectra}
\end{figure*}


\section{Benchmarking}
\label{sec:benchmarking}

We performed the benchmarks on three distinct systems, both consumer and professional hardware. First, an Apple M4 Pro, which uses an ARM architecture, without GPU support since JAX has currently limited support for MPS (Metal Performance Shaders, Apple's CUDA equivalent). Second, an Intel Core Ultra 9 285K, based on x86 architecture, paired with a NVIDIA RTX 5080. Third, an AMD EPYC 7742 64 Cores, paired with an NVIDIA A100. For consistent comparison, all the benchmarking was performed in Docker containers with 8 accessible CPU cores and 8GB of usable memory. The GPU has no hard limit set with the exception of card specific limitations. For every library, an independent Docker container was created with the different package requirements to avoid compatibility issues. We used synthetic data for benchmarking. The peak seeding was shared across all algorithms and the total number of peaks was fixed throughout the benchmarks, meaning no pruning. The peak's FWHM ranges from 6 to 30 with a height from 5 to 100. Gaussian white noise was added with a standard deviation of $0.4$. For all libraries, the spectra were min–max normalized to [0, 1] prior to fitting.

\begin{figure*}[t]
    \centering
    \includegraphics[width=1\linewidth]{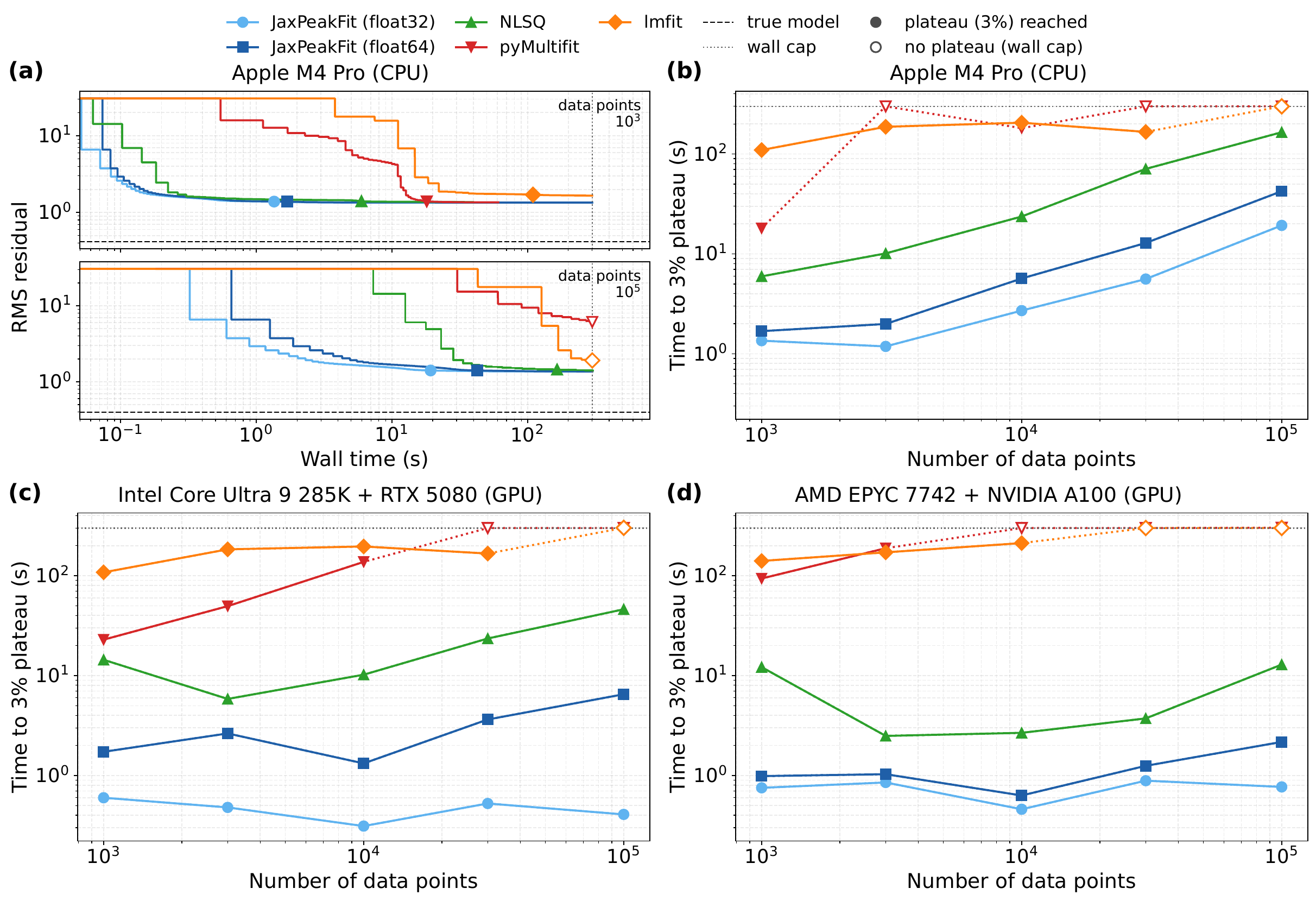}
    \caption{Performance benchmarks across different hardware configurations as a function of the number of data points. (a) RMS residual vs. wall time for Apple M4 Pro with $10^3$ and $10^5$ data points; (b–d) Time to reach 3\% of the plateau vs. number of data points for (b) Apple M4 Pro, (c) Intel Core Ultra 9 285K + RTX 5080, and (d) AMD EPYC 7742 + NVIDIA A100.}
    \label{fig:datasize_benchmark}
\end{figure*}


\subsection{Increasing data points}

\begin{figure*}[t]
    \centering
    \includegraphics[width=1\linewidth]{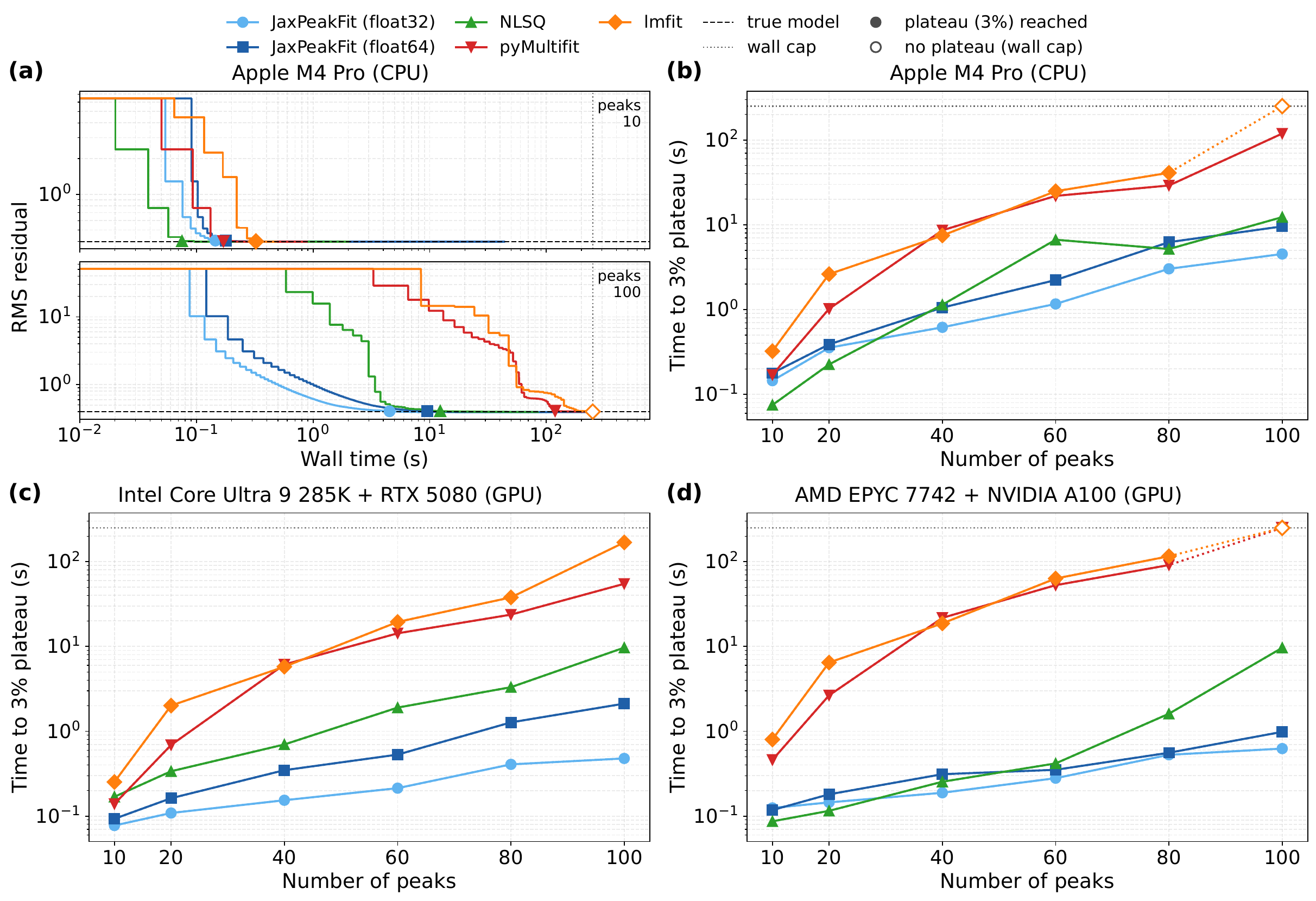}
    \caption{Performance benchmarks across different hardware configurations as a function of the number of fitted peaks. (a) RMS residual vs. wall time for Apple M4 Pro with 10 and 100 peaks; (b–d) Time to reach 3\% of the plateau vs. number of data points for (b) Apple M4 Pro, (c) Intel Core Ultra 9 285K + RTX 5080, and (d) AMD EPYC 7742 + NVIDIA A100.}
    \label{fig:peaknumber_benchmark}
\end{figure*}

The synthetic spectrum used for this benchmark has exactly 100 pseudo-Voigt peaks, mostly overlapping, as shown in \cref{fig:synth_spectra}. Given the initial peak centers, this benchmark measures the root mean square (RMS) residual versus wall time. The test was repeated with increasing sampling size, i.e. increasing discretization for the synthetic spectrum. Thus, we exposed the computation time related to the size of the optimization problem. The process was repeated in the three different hardware configurations. The partial result for the Apple M4 Pro is shown in \cref{fig:datasize_benchmark}\,(a). The latter shows the residual RMS versus the wall time for $10^3$ and $10^5$ data points. When the residual reaches within 3\% of its plateau, the time was recorded and plotted against the data size in \cref{fig:datasize_benchmark}\,(b). From these two figures the differences between algorithms become clearly visible. lmfit was the slowest as expected because of it's large python overhead and \verb|scipy| backbone. pyMultifit only accelerates the process for the smallest data size, it also suffers from the \verb|scipy| optimizer and scales poorly with the number of parameters. Both algorithms did not converge for the $10^5$ data points within the given 300 seconds. NLSQ was faster, even on CPU, this is clearly where the JAX backbone demonstrates superiority by having just-in-time compilation. Both JaxPeakFit implementations achieved the best performance, with the float32 version reaching the plateau 1.25--2.3$\times$ faster than float64 on the M4 Pro. Compared to Levenberg-Marquardt one Adam step is very efficient to compute, hence, speeding up this problem. Furthermore, on  CPU, there seems to be moderate impact on the floating point precision, demonstrating that the fitting speed does not suffer from this limitation. When the wall cap constraint is not triggered, all algorithms converge toward nearly identical results, namely to a local minimum determined by the initial peak seeding. The results for the Intel Core Ultra 9 285K paired with an NVIDIA RTX 5080 are shown in \cref{fig:datasize_benchmark}\,(c). Both NLSQ and JaxPeakFit are running on the GPU and the difference is clearly visible. NLSQ was able for the first time to converge for $10^5$ data points in 40 seconds. JaxPeakFit is the fastest but now the difference between float64 and float32 is getting very large, 3--9.5$\times$ faster for float32. Furthermore, the number of data points does not seem to affect the JaxPeakFit float32 architecture, as the trend is mostly flat and the algorithm manages to converge in less than a second each time. This is probably due to the large amount of float32 CUDA cores; with increasing data points the computational load is just distributed on more and more CUDA cores. lmfit and pyMultifit benefit a bit from the higher clock-speed of the desktop CPU. Finally, to compare the performance with a data center card, a third benchmark is provided in \cref{fig:datasize_benchmark}\,(d). The CPU showed some struggles as the EPYC is not made for single core processes and is limited by the Docker container to only use 8 cores. Furthermore, because of external CPU load, the benchmark was less accurate for lmfit and pyMultifit. However, the GPU trends illustrate the previous arguments: the higher number of float64 cores speeds up both JaxPeakFit (float64) and NLSQ. An additional benchmark for an Intel Core Ultra 7 155H mobile can be found in \autoref{app:additional_information}. \autoref{fig:intel7h_benchmark}\,(a) shows a similar trend to the one observed on the Apple M4 Pro, nevertheless, the x86 processor architecture performs worse than ARM architecture, the overall fit speed is decreased for every algorithm. 
Docker also allows us to monitor hardware resource consumption during execution. \autoref{fig:m4_pro_datasize_ressources} in \autoref{app:additional_information} shows this comparison on the Apple M4 Pro. Both memory consumption and CPU usage increase with data size. NLSQ requires the most memory of all libraries. In terms of CPU usage, the libraries fall into two groups according to their backend. The JAX-based NLSQ and JaxPeakFit show similar CPU usage, as do the \verb|scipy|-based lmfit and pyMultiFit. Overall, JaxPeakFit was faster on all tested CPU and GPU systems. The float32 version was the fastest in all configurations, with the largest advantage on the GPU.

\subsection{Increasing number of peaks}

Another way to increase the complexity of the problem is to fit a higher number of peaks for the same number of data points. To do so, we used synthetic pseudo-Voigt spectra with an increasing number of peaks (10, 20, 40, 60, 80, and 100) distributed on the same $10^4$ data points. Three examples of such spectra are provided in \autoref{app:additional_information} in \cref{fig:synth_trace_spectra}. The results for the same platforms as the first benchmark are given in \cref{fig:peaknumber_benchmark}. The problem being computationally less demanding than the previous benchmark, most algorithms managed to converge within 250 seconds. Furthermore, they converged to a solution which was much closer to the optimum RMS residual as the problem presents fewer overlapping peaks. However, the differences still persist, lmfit and pyMultifit experienced longer times than JAX-based alternatives. NLSQ was faster on the Apple M4 Pro and NVIDIA A100 for a small number of peaks, but was outperformed by JaxPeakFit for larger problems. JaxPeakFit, in its float32 implementation, again showed the best performance on both CPU and GPU, except for the smallest peak numbers (10 and 20 peaks), where NLSQ converged slightly faster. Interestingly, there is no evident advantage of using the NVIDIA A100 GPU over the NVIDIA RTX 5080 as both JaxPeakFit float32 fittings perform the same. As in the previous comparison, the main difference between these cards is their float64 throughput. On the NVIDIA A100, float32 and float64 fits run at comparable speed, whereas the NVIDIA RTX 5080 slows down substantially in float64. 
This behavior is expected, given that consumer GPUs allocate limited hardware resources to float64 arithmetic compared to data center accelerators.
As before, we also report a benchmark on a mobile Intel Core Ultra 7 155H processor in \cref{fig:intel7h_benchmark}\,(b) of \autoref{app:additional_information}. It follows a trend similar to that of the Apple M4 Pro, with slightly longer fit times. This benchmark is still worth including because the Intel Core Ultra 7 mobile processor represents general-purpose laptop hardware.


\subsection{Robustness}

\begin{table*}
  \centering
  \caption{Robustness benchmark (Apple M4 Pro) over 20 starts on a synthetic spectrum with 40 peaks (31 overlapping, i.e.\ with a neighbor closer than one FWHM, and 9 isolated).
  A peak is recovered when its center (relative to FWHM), FWHM and height are within 20\% of ground truth.
  The top rows summarize all starts.
  Group rows give mean $\pm$ standard deviation over starts. Errors are median absolute errors, relative for $w_i$ and $h_i$, and in spectral coordinate units for $c_i$.}
  \label{tab:robustness_recovery}
  \begin{tabular}{ll *{5}{r@{${}\pm{}$}l}}
    \toprule
    \multicolumn{2}{l}{} & \multicolumn{4}{c}{JaxPeakFit} & \pmc{NLSQ} & \pmc{lmfit} & \pmc{pyMultiFit} \\
    \cmidrule(lr){3-6}
    \multicolumn{2}{l}{} & \pmc{float32} & \pmc{float64} & \pmc{} & \pmc{} & \pmc{} \\
    \midrule
    \multicolumn{2}{l}{Median final RMS residual}         & \pmc{0.3976} & \pmc{0.3976} & \pmc{0.3970} & \pmc{0.3970} & \pmc{0.4373} \\
    \multicolumn{2}{l}{Peaks recovered in all 20 starts}  & \pmc{25/40}  & \pmc{25/40}  & \pmc{22/40}  & \pmc{19/40}  & \pmc{11/40}  \\
    \midrule
    \multirow{4}{*}{\shortstack[l]{Isolated\\($n=9$)}}
      & Peaks recovered / start          & 9.00 & 0.00 & 9.00 & 0.00 & 9.00 & 0.00 & 8.95 & 0.22 & 8.70 & 0.47 \\
      & $c_i$ error ($\times10^{-2}$)      & 1.15 & 0.03 & 1.14 & 0.02 & 1.20 & 0.11 & 1.21 & 0.15 & 1.45 & 0.35 \\
      & $w_i$ error (\%)                   & 0.46 & 0.00 & 0.45 & 0.06 & 0.43 & 0.03 & 0.46 & 0.06 & 0.50 & 0.24 \\
      & $h_i$ error (\%)                   & 0.22 & 0.00 & 0.22 & 0.01 & 0.24 & 0.01 & 0.24 & 0.03 & 0.27 & 0.05 \\
    \midrule
    \multirow{4}{*}{\shortstack[l]{Overlapping\\($n=31$)}}
      & Peaks recovered / start          & 20.05 & 1.39 & 20.10 & 1.37 & 18.65 & 1.35 & 20.40 & 1.88 & 17.20 & 2.24 \\
      & $c_i$ error ($\times10^{-2}$)      & 7.94  & 1.72 & 8.10  & 1.83 & 8.83  & 1.61 & 11.46 & 3.65 & 8.08  & 2.18 \\
      & $w_i$ error (\%)                   & 1.32  & 0.16 & 1.32  & 0.18 & 1.40  & 0.14 & 1.56  & 0.53 & 1.44  & 0.53 \\
      & $h_i$ error (\%)                   & 2.26  & 0.65 & 2.28  & 0.65 & 1.95  & 0.72 & 2.37  & 1.13 & 2.03  & 1.04 \\
    \bottomrule
  \end{tabular}
\end{table*}

\begin{figure}[H]
    \centering
    \includegraphics[width=1\linewidth]{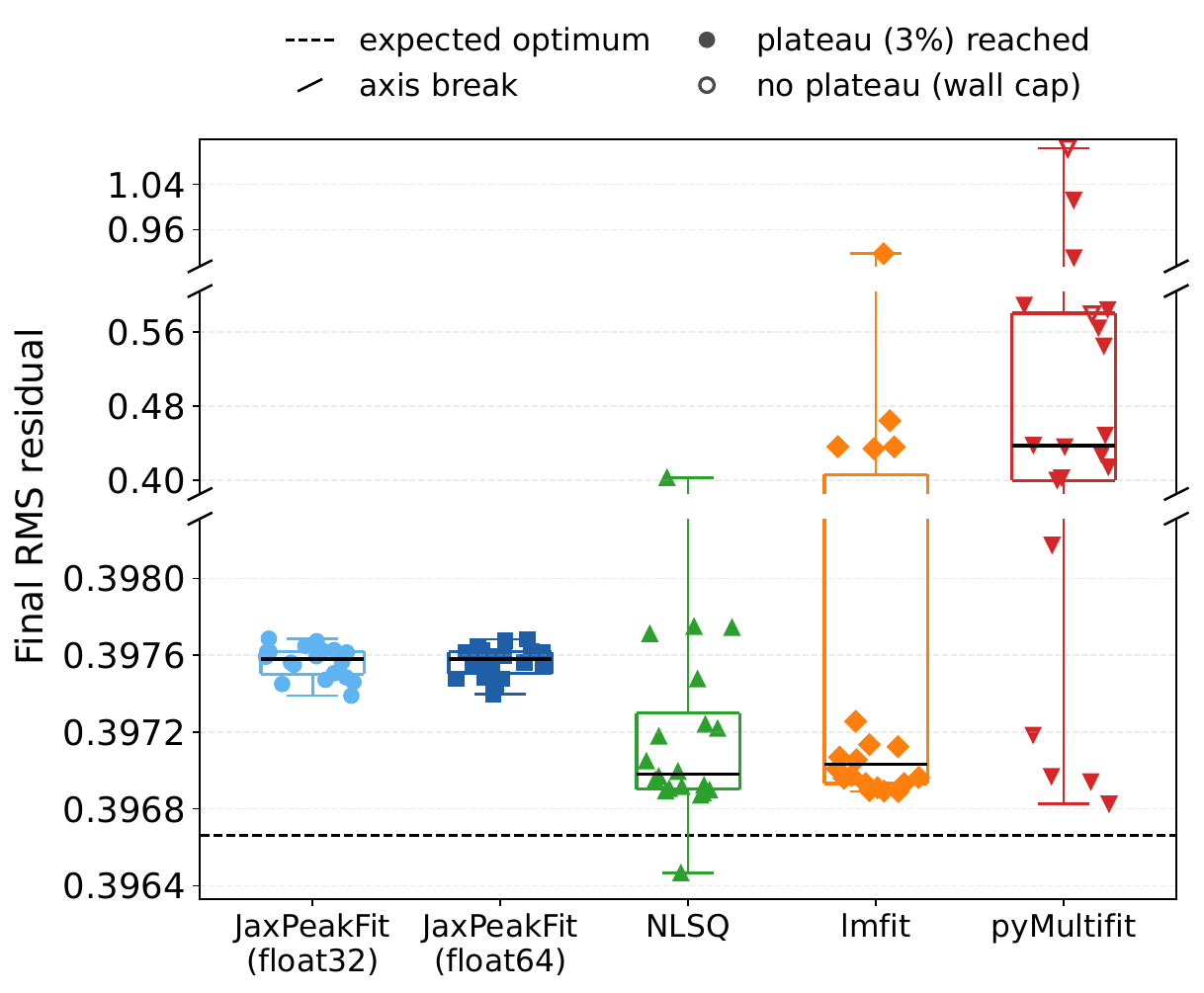}
    \caption{Robustness benchmark (on Apple M4 Pro) for the different libraries. The metric shown is the final RMS residual computed from a synthetic spectrum ($10^4$ data points, 40 peaks). Results show 20 independent iterations with random jitter ($\pm 5$ in the $x$-axis) applied to the initial peak center. }
    \label{fig:stability_benchmark} 
\end{figure}

Robustness is independent of hardware configuration, therefore, this benchmark was only performed on the Apple M4 Pro. One of the previous synthetic spectra was used, namely the 40 peaks distributed on $10^4$ data points (\autoref{app:additional_information}, \cref{fig:synth_trace_spectra}). For every library, we realized 20 independent fittings while modifying the initial center with a random jitter of $\pm 5$ with respect to the true peak positions. We analyzed these 20 starts using two different metrics, the accuracy of the recovered peak parameters, given in \autoref{tab:robustness_recovery} and the robustness of the RMS residuals, given in \cref{fig:stability_benchmark} (Note that errors here are w.r.t. ground truth, i.e. not equivalent to uncertainties in \cref{fig:ex2_uncertanties}). 
Regarding the first metric, we evaluated recovery by attempting to pair each true peak $i$ with a unique fitted peak $j$. A peak $i$ was marked as recovered if there exists a fitted peak $j$ meeting the following thresholds:
\begin{equation}
\begin{cases} 
|c_j - c_i^{\text{GT}}| \le 0.2\, w_i^{\text{GT}} \ \,, \\
|h_j - h_i^{\text{GT}}| \le 0.2\, h_i^{\text{GT}} \ , \\
|w_j - w_i^{\text{GT}}| \le 0.2\, w_i^{\text{GT}} .
\end{cases}
\end{equation}

\noindent The mixing parameter $\eta_i$, which is subject to larger errors, was not used as a recovery criterion. With these criteria, all libraries recovered on average at least 8.7 of the 9 isolated peaks. Of the 31 overlapping peaks, between 17 and 20 were recovered on average, depending on the library. This indicates that peak overlap is the primary limiting factor for recovery, rather than RMS error. Overall, JaxPeakFit was the most consistent library: the same 25 of the 40 peaks were recovered across all 20 starts, against 22 at most for the others. 
While overlapping peaks are naturally more prone to error, since neighboring peaks can compensate for one another and lead to a competing local minimum with a nearly identical RMS residual, the parameter deviations of the recovered peaks from the ground truth remain small, with median errors below 3\%.
Note that here the libraries were provided with near-perfect starting seeds, an automatic peak detection on unseeded spectra will perform worse, especially on overlapping regions. 

\noindent \autoref{fig:stability_benchmark} on the other hand displays the final RMS residual of every run. JaxPeakFit and NLSQ remain highly stable with respect to the jitter applied to the initial peak centers, whereas pyMultifit and lmfit produce outliers far beyond the range of good-quality fits. These are different local minima, pyMultifit stopped on its own convergence criterion, and lmfit had stopped improving before the time limit.  
NLSQ and lmfit reach a median 0.15\,\% lower than JaxPeakFit's: JaxPeakFit settles on a plateau slightly above the minimum reached by the other two. This difference is small compared with the Gaussian white noise added to the spectrum and does not affect peak recovery, as shown in \autoref{tab:robustness_recovery}.

\section{Conclusion}
\label{sec:conclusion}

We introduced JaxPeakFit, a multi-peak fitting solution for Gaussian, Lorentzian, and (split) pseudo-Voigt profiles. It is applicable to one-dimensional data, leveraging automatic differentiation (AD) and Adam optimizer, implemented in JAX. Additional features are presented, including a peak seeding algorithm, as well as peak pruning and a simple baseline correction. Two small examples illustrate the profiles, datatype, and capabilities of the proposed method. The benchmarks show that JaxPeakFit outperforms established fitting libraries such as lmfit, pyMultiFit, and NLSQ in speed on both CPU and GPU, while achieving comparable fitting accuracy. Robustness was tested and found to be highly consistent with regard to the initial peak seeding even when some jitter was applied. In the robustness benchmark, lmfit and NLSQ reach a slightly lower median residual (0.15\,\%), at the cost of a larger spread between starts. JaxPeakFit recovers as many peaks as lmfit and slightly more than NLSQ, and it does so more consistently: 25 of the 40 peaks are recovered across all 20 starts, against 19 for lmfit and 22 for NLSQ. The float32 implementation of JaxPeakFit is the fastest fitting method on nearly all benchmarks both CPU and GPU, converging in around 0.5 seconds for various problem sizes on NVIDIA consumer grade GPUs. Thus opening the possibility to do real time fitting without the need of expensive server GPUs. In Raman spectroscopy specifically, this could enable to fit entire hyperspectral maps by batching over thousands of spectra, turning peak position, width, and area into spatially resolved chemical images. 


\section*{Acknowledgments}

We acknowledge the Swiss National Science Foundation’s support for the ongoing CADEPE-THA project (CR00-5-239801/10.005.506).

\section*{Data Availability}

The source code for the algorithm, examples and benchmarks is available on \href{https://github.com/EpsilEric/JaxPeakFit}{GitHub} \cite{freiermuth2026jaxpeakfit}.



\bibliography{references}

@article{newville_2014_11813,
  author       = {Newville, Matthew and
                  Stensitzki, Till and
                  Allen, Daniel B. and
                  Ingargiola,  Antonino},
  title        = {LMFIT: Non-Linear Least-Square Minimization and
                   Curve-Fitting for Python
                  },
  IGNOREmonth        = sep,
  year         = 2014,
  publisher    = {Zenodo},
  version      = {0.8.0},
  doi          = {10.5281/zenodo.11813},
  IGNOREurl          = {https://doi.org/10.5281/zenodo.11813},
}

@article{Bukhari2025,
  author = {Bukhari, Syed Ali Mohsin and Siddique, Iqra and Ali, Asad},
  title = {pyMultiFit: A Python library for fitting data with multiple models},
  journal = {Journal of Open Source Software},
  IGNOREvolume = {10},
  IGNOREnumber = {114},
  IGNOREpages = {9295},
  year = {2025},
  doi = {10.21105/joss.09295},
}

@article{Yin2026,
  author  = {Yin, Xiangyu and Di, Zichao and Antipova, Olga and
             Chen, Si and Jiang, Yi and Glowacki, Arthur},
  title   = {{MapsTorch}: automatic differentiation for {X}-ray
             fluorescence data analysis},
  journal = {Journal of Synchrotron Radiation},
  IGNOREvolume  = {33},
  IGNOREnumber  = {1},
  IGNOREpages   = {235--245},
  year    = {2026},
  doi     = {10.1107/S160057752501032X},
}

@article{hofer2022jaxfit,
  title={JAXFit: Trust Region Method for Nonlinear Least-Squares Curve Fitting on the GPU},
  author={Hofer, Lucas R. and Krstaji{\'c}, Milan and Smith, Robert P.},
  journal={arXiv preprint},
  doi ={10.48550/arXiv.2208.12187},
  year={2022}
}

@article{4speak,
author = {Liland, Kristian},
year = {2015},
IGNOREmonth = {02},
IGNOREpages = {},
title = {4S Peak Filling - Baseline estimation by iterative mean suppression},
IGNOREvolume = {5},
journal = {MethodsX},
doi = {10.1016/j.mex.2015.02.009}
}

@article{virtanen2020scipy,
  title={SciPy 1.0: fundamental algorithms for scientific computing in Python},
  author={Virtanen, Pauli and Gommers, Ralf and Oliphant, Travis E and Haberland, Matt and Reddy, Tyler and Cournapeau, David and Burovski, Evgeni and Peterson, Pearu and Weckesser, Warren and Bright, Jonathan and others},
  journal={Nature methods},
  IGNOREvolume={17},
  IGNOREnumber={3},
  IGNOREpages={261--272},
  year={2020},
  doi={10.1038/s41592-019-0686-2},
  publisher={Nature Publishing Group US New York}
}

@misc{nvidia2025blackwell,
  author       = {{NVIDIA Corporation}},
  title        = {{NVIDIA RTX Blackwell GPU Architecture}},
  howpublished = {Whitepaper},
  year         = {2025},
  url          = {https://images.nvidia.com/aem-dam/Solutions/geforce/blackwell/nvidia-rtx-blackwell-gpu-architecture.pdf},
  note         = {Accessed: 2026-10-14}
}

@software{jax2018github,
  author = {James Bradbury and Roy Frostig and Peter Hawkins and Matthew James Johnson and Yash Katariya and Chris Leary and Dougal Maclaurin and George Necula and Adam Paszke and Jake Vander{P}las and Skye Wanderman-{M}ilne and Qiao Zhang},
  title = {{JAX}: composable transformations of {P}ython+{N}um{P}y programs},
  url = {http://github.com/jax-ml/jax},
  version = {0.3.13},
  year = {2018},
}

@article{kingma2014adam,
  title={Adam: A method for stochastic optimization},
  author={Kingma, Diederik P and Ba, Jimmy},
  journal={arXiv preprint},
  doi = {10.48550/arXiv.1412.6980},
  year={2014}
}

@misc{freiermuth2026jaxpeakfit,
  author       = {Freiermuth, Eric},
  title        = {{JaxPeakFit}: Accelerated Multi-Peak Fitting with {JAX}},
  year         = {2026},
  url = {https://github.com/EpsilEric/JaxPeakFit},
}

@article{Yuan2017An,
title={An Empirical Study on Raman Peak Fitting and Its Application to Raman Quantitative Research},
author = {Xueyin Yuan and Robert A. Mayanovic},
journal={Applied Spectroscopy},
year={2017},
IGNOREvolume={71},
IGNOREpages={2325 - 2338},
doi={10.1177/0003702817721527}
}

@article{Jones2019Raman,
title={Raman Techniques: Fundamentals and Frontiers},
author = {Robin R. Jones and David C. Hooper and Liwu Zhang and Daniel Wolverson and Ventsislav K. Valev},
journal={Nanoscale Research Letters},
year={2019},
IGNOREvolume={14},
doi={10.1186/s11671-019-3039-2}
}

@article{DeWeijer1994CURVE-FITTING,
title={CURVE-FITTING USING NATURAL COMPUTATION},
author = {A. P. de Weijer and Carlos B. Lucasius and Lutgarde M. C. Buydens and Gerrit Kateman and H. M. Heuvel and H. Mannee},
journal={Analytical Chemistry},
year={1994},
IGNOREvolume={66},
IGNOREpages={23-31},
doi={10.1021/ac00073a006}
}

@article{Levenberg1944A,
title={A METHOD FOR THE SOLUTION OF CERTAIN NON – LINEAR PROBLEMS IN LEAST SQUARES},
author={Kenneth Levenberg},
journal={Quarterly of Applied Mathematics},
year={1944},
IGNOREvolume={2},
IGNOREpages={164-168},
doi={10.1090/qam/10666}
}

@article{Marquardt1963An,
title={An Algorithm for Least-Squares Estimation of Nonlinear Parameters},
author = {Donald W. Marquardt},
journal={Journal of The Society for Industrial and Applied Mathematics},
year={1963},
IGNOREvolume={11},
IGNOREpages={431-441},
doi={10.1137/0111030}
}

@article{Rimskaya2024MultiWavelength,
  author    = {Rimskaya, Elena and Gorevoy, Alexey and Shelygina, Svetlana and Perevedentseva, Elena and Timurzieva, Alina and Saraeva, Irina and Melnik, Nikolay and Kudryashov, Sergey and Kuchmizhak, Aleksandr},
  title     = {Multi-Wavelength Raman Differentiation of Malignant Skin Neoplasms},
  journal   = {International Journal of Molecular Sciences},
  year      = {2024},
  IGNOREvolume    = {25},
  IGNOREnumber    = {13},
  IGNOREpages     = {7422},
  IGNOREissn      = {1422-0067},
  doi       = {10.3390/ijms25137422},
  IGNOREurl       = {https://www.mdpi.com/1422-0067/25/13/7422},
}

@article{Abramczyk2018,
  author  = {Abramczyk, Halina and Imiela, Anna},
  title   = {The biochemical, nanomechanical and chemometric signatures of brain cancer},
  journal = {Spectrochimica Acta Part A: Molecular and Biomolecular Spectroscopy},
  year    = {2018},
  IGNOREvolume  = {188},
  IGNOREpages   = {8--19},
  IGNOREissn    = {1386-1425},
  doi     = {10.1016/j.saa.2017.06.037},
  IGNOREurl     = {https://www.sciencedirect.com/science/article/pii/S1386142517305152}
}

@Article{ijms20143398,
AUTHOR = {Brozek-Pluska, Beata and Musial, Jacek and Kordek, Radzislaw and Abramczyk, Halina},
TITLE = {Analysis of Human Colon by Raman Spectroscopy and Imaging-Elucidation of Biochemical Changes in Carcinogenesis},
JOURNAL = {International Journal of Molecular Sciences},
VOLUME = {20},
YEAR = {2019},
IGNORENUMBER = {14},
IGNOREARTICLE-NUMBER = {3398},
IGNOREURL = {https://www.mdpi.com/1422-0067/20/14/3398},
IGNOREPubMedID = {31295965},
IGNOREISSN = {1422-0067},
DOI = {10.3390/ijms20143398},
}

@article{Huang2003,
  author  = {Huang, Zhiwei and McWilliams, Annette and Lui, Harvey and McLean, David I. and Lam, Stephen and Zeng, Haishan},
  title   = {Near-infrared {Raman} spectroscopy for optical diagnosis of lung cancer},
  journal = {International Journal of Cancer},
  year    = {2003},
  IGNOREvolume  = {107},
  IGNOREnumber  = {6},
  IGNOREpages   = {1047--1052},
  doi     = {10.1002/ijc.11500},
}

@article{Meier2005,
  author  = {Meier, Robert J.},
  title   = {On art and science in curve-fitting vibrational spectra},
  journal = {Vibrational Spectroscopy},
  year    = {2005},
  IGNOREvolume  = {39},
  IGNOREnumber  = {2},
  IGNOREpages   = {266--269},
  doi     = {10.1016/j.vibspec.2005.03.003},
}

@article{mourant2006comparison,
  title={Comparison of vibrational spectroscopy to biochemical and flow cytometry methods for analysis of the basic biochemical composition of mammalian cells},
  author={Mourant, Judith R and Dominguez, Jorge and Carpenter, Susan and Short, Kurt W and Powers, Tamara M and Michalczyk, Ryszard and Kunapareddy, Nagapratima and Guerra, Anabel and Freyer, James P},
  journal={Journal of biomedical optics},
  IGNOREvolume={11},
  IGNOREnumber={6},
  IGNOREpages={064024--064024},
  year={2006},
  IGNOREpublisher={Society of Photo-Optical Instrumentation Engineers},
  doi = {10.1117/1.2400213},
}

@book{lee2013smooth,
  author    = {Lee, John M.},
  title     = {Introduction to Smooth Manifolds},
  edition   = {2},
  series    = {Graduate Texts in Mathematics},
  volume    = {218},
  publisher = {Springer},
  address   = {New York},
  year      = {2013},
  doi       = {10.1007/978-1-4419-9982-5}
}

\onecolumn 
\appendix

\section{Additional Information}
\label{app:additional_information}

\begin{figure}[H]
    \centering
    \includegraphics[width=1\linewidth]{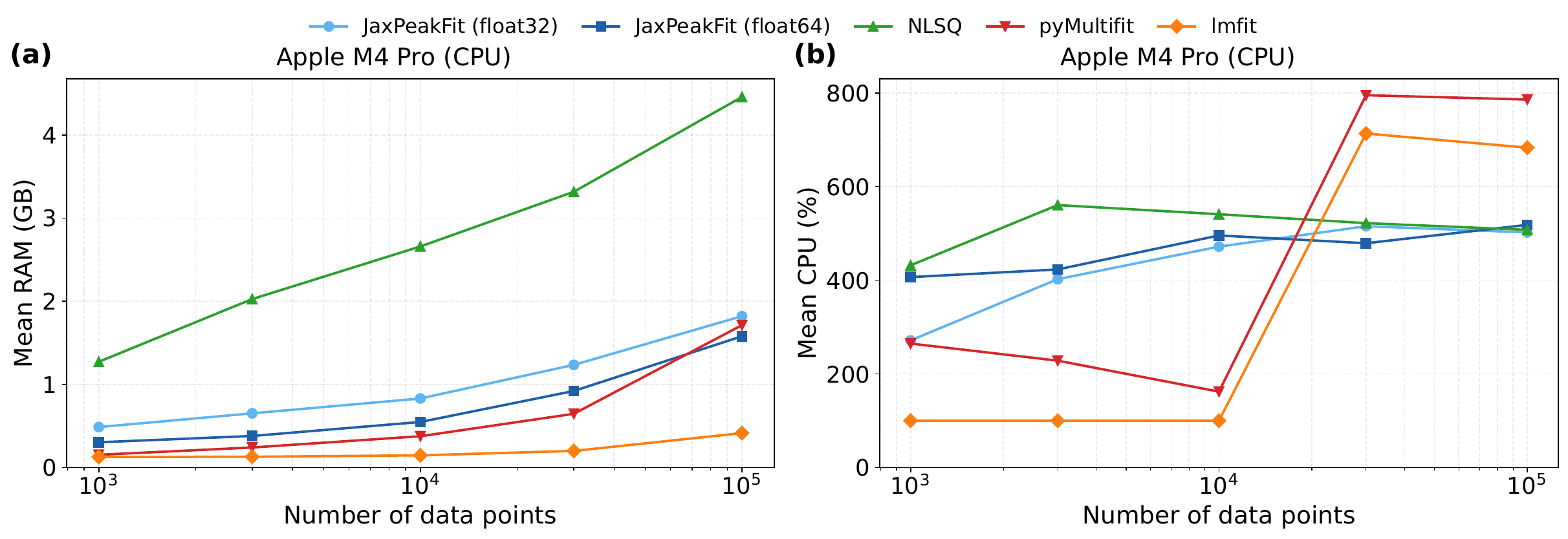}
    \caption{Hardware resource consumption during first benchmark for (a) the system memory, (b) the CPU usage.}
    \label{fig:m4_pro_datasize_ressources}
\end{figure}

\begin{figure}[H]
    \centering
    \includegraphics[width=0.98\linewidth]{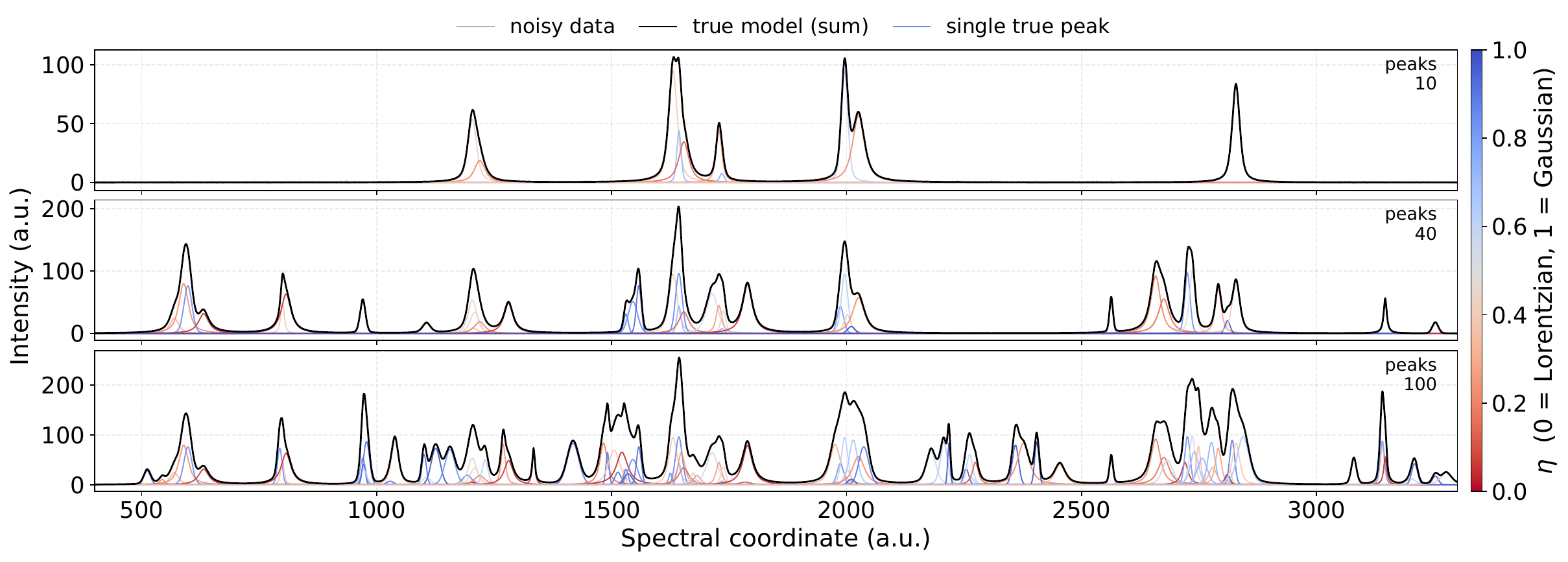}
    \caption{Synthetic pseudo-Voigt spectra for different numbers of peaks ($10^4$ data points, gaussian white noise of standard deviation 0.4). They are the ground truth of the second benchmark and, for 40 peaks, of the robustness benchmark.}
    \label{fig:synth_trace_spectra}
\end{figure}

\begin{figure}[H]
    \centering
    \includegraphics[width=1\linewidth]{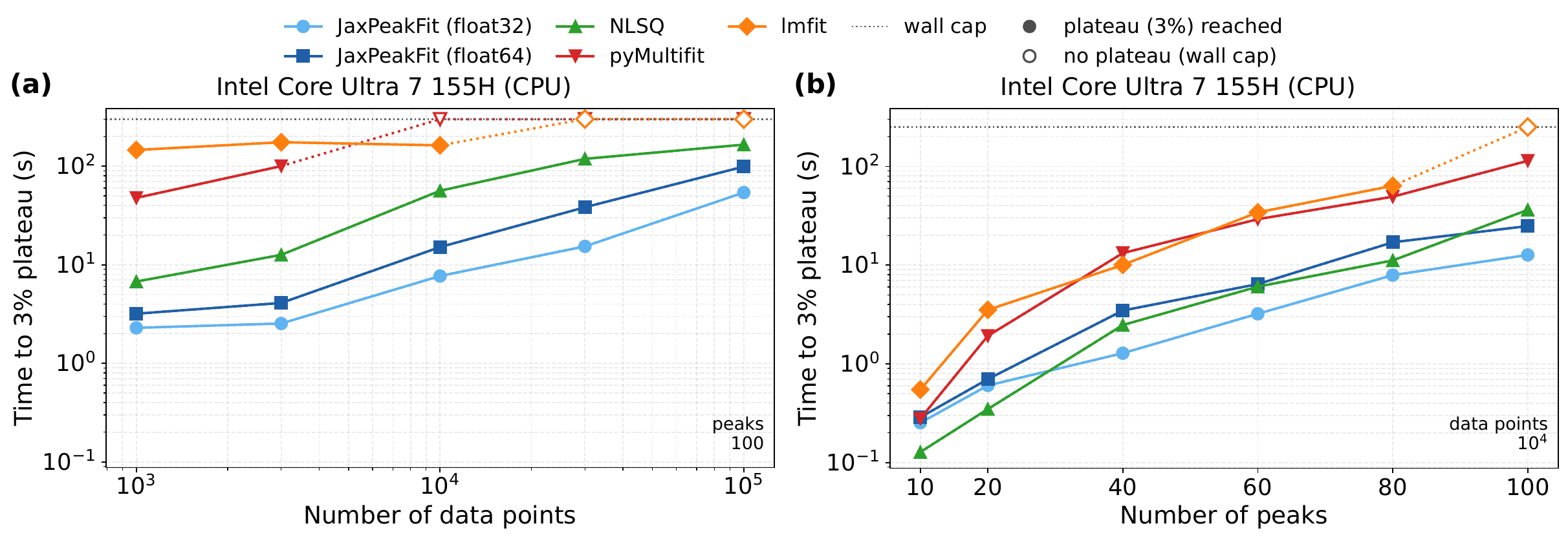}
    \caption{Performance benchmarks on Intel Core Ultra 7 155H as a function of the (a) the number of data points and (b) the number of fitted peaks.}
    \label{fig:intel7h_benchmark}
\end{figure}

\section{Split pseudo-Voigt model and reparameterization}\label{app:B_split_pseudo_voigt}

In this small section, we introduce in more detail the split pseudo-Voigt model. To provide context for the derivation, we recall the function as formulated in Eq.\,\eqref{eq:split_pseudo_voigt}:

\begin{equation*}
SpV(x_k; c_i, w_i, h_i, \eta_i, a_i) = \begin{cases}
\eta_i\, G(x_k; c_i, \underbrace{w_i(1-a_i)}_{w_i^L}, h_i) + (1-\eta_i)\, L(x_k; c_i, \underbrace{w_i(1-a_i)}_{w_i^L}, h_i) & x_k < c_i \\
\eta_i\, G(x_k; c_i, \underbrace{w_i(1+a_i)}_{w_i^R}, h_i) + (1-\eta_i)\, L(x_k; c_i, \underbrace{w_i(1+a_i)}_{w_i^R}, h_i) & x_k \ge c_i
\end{cases}
\end{equation*}



\begin{figure}[H]
    \centering
    \begin{minipage}{0.44\textwidth}

    \noindent \autoref{figapp:split_pseudo_voigt_example} gives an overview of this peak function and how the parameters are defined. Starting from this representation with $w_i^R$ and $w_i^L$ we defined $a_i$ and $w_i$ (Recall Eq.\,(\ref{eq:a_and_w})) 
    
    \begin{equation*}
        a_i  = \dfrac{w_i^R - w_i^L}{w_i^R + w_i^L}, \ \text{and}\ w_i=\dfrac{w^R_i+w^L_i}{2} \ ,
    \end{equation*}

    where that $w_i^R + w_i^L \neq 0$. We can recover the original representation by substituting $w_i^R - w_i^L = 2a_i w_i$ and $w_i^R + w_i^L = 2w_i$ into the system, yielding:

    \begin{equation}
      \begin{cases}
        w_i^L = w_i(1-a_i) \\
        w_i^R = w_i(1+a_i) \quad  .
      \end{cases}
    \end{equation}

    Consequently, the transformation $\Phi$ and its inverse $\Phi^{-1}$ are given by 

\begin{equation}
\begin{aligned}
  &\Phi(a_i, w_i) = \bigl(w_i(1-a_i),\, w_i(1+a_i)\bigr), \quad \text{and} \\[6pt]
  &\Phi^{-1}(w_i^L, w_i^R) = \left(\frac{w_i^R - w_i^L}{w_i^R + w_i^L},\, \frac{w_i^R + w_i^L}{2}\right).
\end{aligned}
\label{eq:split_width_map}
\end{equation}
    
    \end{minipage}
    \hfill 
    \begin{minipage}{0.54\textwidth}
        \centering
        \includegraphics[width=\linewidth]{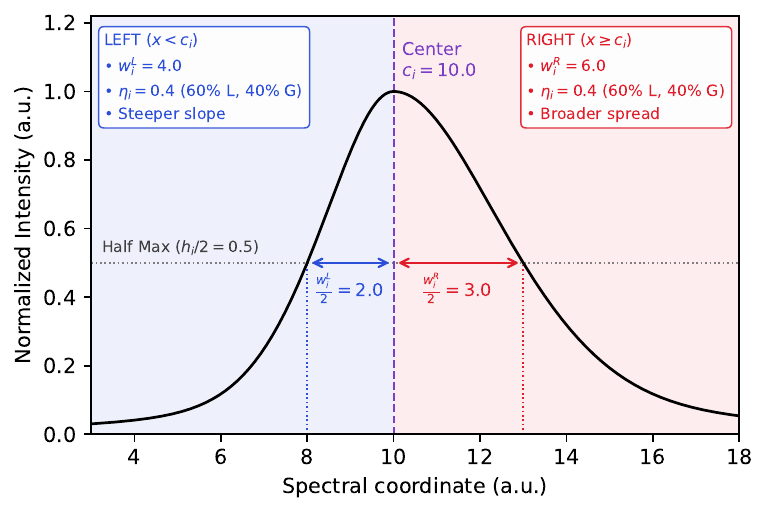}
        \caption{Parameterization of an asymmetric split pseudo-Voigt peak. A peak of amplitude $h_i$ centered at $c_i$ (dashed violet line) combines Lorentzian and Gaussian profiles via a shared mixing weight $\eta_i \in [0, 1]$. The curve is partitioned at $c_i$ into left ($x < c_i$, blue) and right ($x \ge c_i$, red) regimes governed by independent half-widths at half-maximum ($w_i^L/2$ and $w_i^R/2$) evaluated at $h_i/2$.}
        \label{figapp:split_pseudo_voigt_example}
    \end{minipage}
\end{figure}

\noindent Since $w_i$, $w_i^R$ and $w_i^L$ are strictly positive, we can conclude $w_i^R - w_i^L \neq 0$ or $w_i^R + w_i^L \neq 0$.  Given these conditions, both the transformation and it's inverse are $C^\infty$ (rational functions). To ensure this change of variables is valid for optimization, we verify that the determinant of the Jacobian is not vanishing, 

\begin{equation}
    J = 
    \begin{pmatrix}
        \frac{\partial w_i^L}{\partial a_i} & \frac{\partial w_i^R}{\partial a_i}\\[8pt]
        \frac{\partial w_i^L}{\partial w_i} & \frac{\partial w_i^R}{\partial w_i}\\
    \end{pmatrix} = 
    \begin{pmatrix}
    -w_i & w_i \\
    1-a_i & 1+a_i
    \end{pmatrix}
    \implies |J| = -2w_i \neq 0 \ .
\end{equation}

\noindent This change of variables is $C^\infty$, bijective and has a non-vanishing Jacobian
($|J| = -2w_i$), and therefore establishes a diffeomorphism \cite{lee2013smooth}
from $(a_i, w_i) \in (-1,1)\times\mathbb{R}_{>0}$ onto $(w_i^L, w_i^R) \in \mathbb{R}_{>0}^2$.
The reparameterization therefore preserves parameter identifiability and provides
well-defined gradients for automatic differentiation.

\end{document}